\documentclass{article}

\usepackage[sglblindworkshop, final]{neurips_2026}
\workshoptitle{World Models in Physical AI}

\usepackage[utf8]{inputenc}
\usepackage[T1]{fontenc}
\usepackage[hidelinks]{hyperref}
\usepackage{url}
\usepackage{booktabs}
\usepackage{amsfonts}
\usepackage{amsmath}
\usepackage{nicefrac}
\usepackage{microtype}
\usepackage{xcolor}
\usepackage{graphicx}
\usepackage{caption}

\title{Agent-Guided Ensemble Planning:\\
nuReasoning Challenge 2026 1\textsuperscript{st} Place Solution}

\author{%
  Weicheng Zheng$^{1,2,*}$ \quad Qiao Sun$^{2,*}$ \quad Bin Zhang$^2$ \quad Baoyun Wang$^{3}$ \\
  \textbf{Wenbo Wang$^4$ \quad Fei Su$^4$ \quad Yin Zhou$^4$ \quad Hang Zhao$^{1,2,\dagger}$} \\
  Team MARS Lab \\
  $^1$IIIS, Tsinghua University \qquad $^2$Shanghai Qi Zhi Institute \qquad $^3$Tongji University \\
  $^4$Guangzhou Automobile Group Co., Ltd. \\
  $^{*}$Equal contribution \qquad $^{\dagger}$Corresponding author: \texttt{hangzhao@mail.tsinghua.edu.cn} \\
  Code: \url{https://github.com/Tsinghua-MARS-Lab/AgenticDrive}
}

\begin{document}

\maketitle

\begin{abstract}
Autonomous driving is multimodal, and modern end-to-end planners, including vision-language-action (VLA) models that
write plans as text, output trajectory distributions; yet a vehicle executes one plan, so the core problem is
extracting the best one. Pointwise averaging is the natural start: the mean minimizes expected squared error, and
averaging across diverse models cancels errors that extra samples from one model cannot. When samples split into
distinct maneuvers, such as turning left or right, however, the mean is an unsafe compromise. A coding agent with tools judges such scenes well but writes slower, less human-like plans than the VLAs, so we
average VLA samples within a mode and let the agent choose across modes: we pool 64 samples from each of five
diverse VLA models, and where the mean is far from every sample, the agent investigates the scene via tool calls to
pick one maneuver. This lifts test planning from 0.7845 (greedy) to 0.8292; with expanded VQA training (0.8373),
our entry ranks 1\textsuperscript{st} at 0.8312.
\end{abstract}

\section{Introduction}

Driving is multimodal: in the same scene, the ego vehicle may reasonably yield or go, keep its lane or change it.
Modern end-to-end planners, including autoregressive VLA models, output such multimodal trajectory distributions, yet the
vehicle executes only one, so extracting the best executable trajectory is the core problem. We approach it
progressively, from sample averaging and model ensembles to agent-guided mode selection. Our planners build on Alpamayo~\citep{nvidia2025alpamayo} and write plans as
text following DriveMA~\citep{zheng2026drivema}. Greedy decoding returns a suboptimal conservative
mode~\citep{eikema2020map}, whereas minimum-Bayes-risk decoding~\citep{kumar2004mbr} (pointwise averaging under squared
error) and diverse ensembles~\citep{krogh1995ensembles,lakshminarayanan2017ensembles} cancel uncorrelated errors.

\begin{figure}[t]
  \centering
  \includegraphics[width=\linewidth]{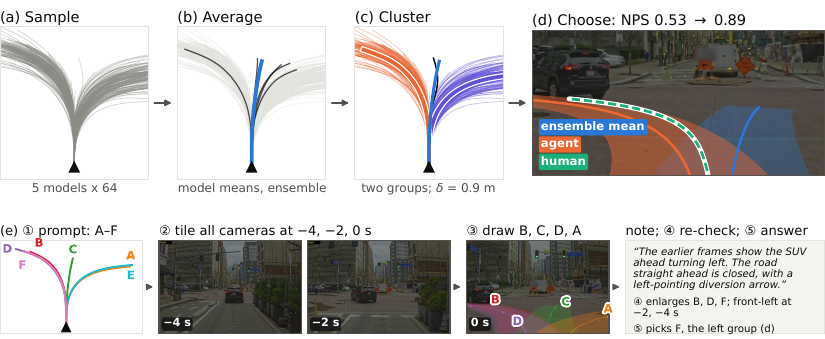}
  \caption{Planning on a validation clip. (a) Five VLA models sample 64 plans each. (b) Per-model means (thin) and the
  ensemble mean (blue). (c) The samples form a left and a right group (thick: group means); the mean drives between
  them, straight toward the closed lane, $\delta=0.9$\,m from its nearest sample. (d) The agent picks the left group;
  human: green; title: NPS of the mean $\rightarrow$ the agent's choice. (e) The agent's run (122\,s, 4 shell calls, 9 image
  views): \textcircled{\scriptsize 1} the six candidates in its prompt (redrawn; C: the mean),
  \textcircled{\scriptsize 2} front tiles of camera mosaics it viewed, \textcircled{\scriptsize 3} its own drawing.}
  \label{fig:method}
\end{figure}

However, averaging fails when samples split across incompatible maneuvers, such as left versus right or stop versus
go: the mean steers between lanes or toward an obstacle (Figure~\ref{fig:method}c). On the 120 validation clips where
the mean is farthest from every sample, it scores 0.599 NPS against 0.749 overall, while the best cluster mean reaches
0.763. Picking a mode needs small cues across cameras and past frames, such as a diversion arrow. A coding agent with tools reads such cues, yet the plans it writes are slower and less human-like than
the VLAs' (0.057 NPS lower on the 480 most divergent clips), so VLAs should write and the agent choose.

We therefore \emph{average within a mode and choose across modes} (Figure~\ref{fig:method}) with two planning components: (1) a diverse ensemble of five VLA models
(Section~\ref{sec:pool}); and (2) agentic mode selection, where a label-free divergence score sends
high-disagreement clips to the agent, which picks one cluster
(Section~\ref{sec:agent}). For the companion scene-reasoning track of the nuReasoning Challenge
2026~\citep{huang2026nureasoning}, we expand weak question types and synthesize tasks from annotations
(Section~\ref{sec:vqa}), ranking 1\textsuperscript{st} overall at 0.8312.

\section{Method}

\subsection{Base VLA planner}

All planners use the 10B vision-language backbone of Alpamayo~1.5~\citep{nvidia2025alpamayo}. Given the three front
cameras from $t-0.3$ to $0$\,s, navigation command, speed, acceleration, past 1.5\,s ego states, and route, each follows DriveMA~\citep{zheng2026drivema}, writing a driving decision (longitudinal and lateral meta-actions, e.g.,
\emph{slow down gently; turn left}), then five per-second displacements. A cubic spline from current velocity gives the submitted poses. We sample at temperature 1.0.

\subsection{Diverse ensemble and pointwise averaging}
\label{sec:pool}

For $K$ sampled plans $s_1,\dots,s_K$ (five waypoints each) and the human trajectory $y$,
\begin{equation}
  \tfrac1K\textstyle\sum_{k}\lVert s_k-y\rVert^2 = \lVert \bar s-y\rVert^2 + \tfrac1K\sum_{k}\lVert s_k-\bar s\rVert^2 ,
  \label{eq:bv}
\end{equation}
so the mean $\bar s$ is the minimum-Bayes-risk plan under squared error, beating a typical sample by the spread (23.4 of Joint's 60.2\,m$^2$). An ensemble mean $\bar p=\sum_m w_m\bar s_m$ obeys
$\lVert \bar p-y\rVert^2 = \sum_m w_m\lVert \bar s_m-y\rVert^2 - \sum_m w_m\lVert \bar s_m-\bar p\rVert^2$, gaining from disagreement~\citep{krogh1995ensembles}.

Since extra samples from one model cannot decorrelate systematic errors, our five members each change one design choice
(Table~\ref{tab:members}): \textbf{Joint} co-trains planning and VQA, while \textbf{AD-Pretrain} uses DriveMA's
two-stage domain pre-training~\citep{zheng2026drivema}; \textbf{Object} names critical objects instead of the decision
via LoRA; \textbf{WOD-init} initializes from Alpamayo~1.5 trained on WOD-E2E~\citep{xu2025wode2e}; and \textbf{RL}
tunes Joint with GRPO~\citep{shao2024deepseekmath} using a leave-one-out reward
$r_i=\mathrm{NPS}(\bar s)-\mathrm{NPS}(\bar s_{-i})$ ($\bar s_{-i}$ omits plan $i$), optimizing for the mean.
The base plan is the weighted mean of all $5\times64$ samples.

\begin{table}[t]
  \caption{Ensemble members; each changes one design choice of the planner.}
  \label{tab:members}
  \centering
  \small
  \setlength{\tabcolsep}{5pt}
  \begin{tabular}{lllll}
    \toprule
    Model & Initialization & Training & Written before the plan & Weight \\
    \midrule
    Joint & Alpamayo 1.5 & planning + VQA, jointly & driving decision & 1 \\
    AD-Pretrain & Alpamayo 1.5 & AD knowledge, then planning & driving decision & 1 \\
    Object & AD-Pretrain & LoRA & critical objects & 2 \\
    RL & Joint & GRPO, leave-one-out reward & driving decision & 1 \\
    WOD-init & WOD-E2E (DriveMA) & planning + VQA, jointly & driving decision & 1 \\
    \bottomrule
  \end{tabular}
\end{table}

\subsection{Agentic mode selection}
\label{sec:agent}

\paragraph{Split detection and candidates.}
When samples split across maneuvers, $\bar p$ falls in a low-density gap between clusters. We detect splits without
labels by the mean's distance to its nearest sample, $\delta=\min_k \frac15\sum_{t}\lVert s_{k,t}-\bar p_t\rVert$, and
send clips with the largest $\delta$ to the agent. Candidates are the ensemble mean, the weighted means of major
clusters (average linkage, 4\,m cut, $\ge$10\% weight), and the means of left, straight, and right groups
($\pm30^\circ$ heading change at 5\,s).

\paragraph{Coding-agent investigation.}
Because decisive cues are small and spread over cameras and time, we let a coding agent inspect each flagged clip
instead of scoring fixed images, similar to DriveAgent-R1~\citep{zheng2026driveagentr1}, whose VLM calls vision tools to ground
decisions in visual evidence. Our Codex CLI harness gives GPT-6.1-sol an isolated sandbox with everything known up
to $t$ (all eight cameras at 10\,Hz over the past ${\sim}10$\,s, ego states, route, candidates) and two tools: a Python
shell with our drawing library, and an image viewer. Over multiple rounds, the agent steps back in time, draws
candidates on any camera, and enlarges details (Figure~\ref{fig:method}e). Prompted with the metric, it returns a
choice, ranking, and reason, keeping the mean unless another mode is clearly better.

\begin{table}[t]
  \centering
  \footnotesize
  \setlength{\tabcolsep}{2.4pt}
  \begin{minipage}[t]{0.545\linewidth}
    \centering
    \captionof{table}{Leaderboard.}
    \label{tab:leaderboard}
    \begin{tabular}{rlccc}
      \toprule
      & Team & Final & Planning & Reasoning \\
      \midrule
      1 & \textbf{MARS Lab (ours)} & \textbf{0.8312} & \textbf{0.8292} & \textbf{0.8373} \\
      2 & HKUST VIL $\times$ DeepRoute.ai & 0.8302 & 0.8286 & 0.8350 \\
      & ZSD & 0.8258 & 0.8227 & 0.8350 \\
      & SimForge & 0.8233 & 0.8224 & 0.8260 \\
      & SSAD Collab & 0.7691 & 0.7953 & 0.6903 \\
      & NYCU\_CSSP917\_Lab & 0.7444 & 0.7455 & 0.7410 \\
      \midrule
      & Baseline$^\ddagger$ & 0.6952 & 0.7294 & 0.5923 \\
      \bottomrule
    \end{tabular}\\[1pt]
    \raggedright\scriptsize $^\ddagger$ nuVLA planning + Qwen3.5-4B reasoning SFT.
  \end{minipage}\hfill
  \begin{minipage}[t]{0.435\linewidth}
    \centering
    \captionof{table}{Test planning by component.}
    \label{tab:ablation}
    \begin{tabular}{lc}
      \toprule
      Planner & NPS \\
      \midrule
      Joint, greedy decoding & 0.7845 \\
      Joint, mean of 64 samples & 0.8014 \\
      + AD-Pretrain; + RL & 0.8164; 0.8175 \\
      + Object, + WOD-init$^\dagger$ & 0.8199 \\
      Object at double weight & 0.8228 \\
      + agent selection on top 120 clips & 0.8259 \\
      + agent selection on top 480 clips & \textbf{0.8292} \\
      \bottomrule
    \end{tabular}\\[1pt]
    \raggedright\scriptsize Top $N$: the $N$ test clips with the largest $\delta$ (Section~\ref{sec:agent}).\\
    $^\dagger$ with the validation fine-tuning of Joint and AD-Pretrain.
  \end{minipage}
\end{table}

\subsection{Scene reasoning: data mix and augmentation}
\label{sec:vqa}

For scene reasoning, the training data mix matters most. From the WOD-E2E checkpoint, we jointly fine-tune on planning
and 1,024,611 QA pairs (43 types, 9,888 clips at 1\,Hz): instead of equal quotas, we expand weak types (${\sim}$200K
distance, 150K future-motion, 115K image-region) while retaining all decision, risk, and unsafe-action queries
alongside numerical and text tasks. We further synthesize scenario, critical-component, counterfactual-risk, map,
lead-vehicle, ego-motion, and traffic-light tasks from annotations, maps, and trajectories. Packed QA pairs attend only
to themselves and the shared eight-camera images at $t-1$ and $t$\,s.

\section{Experiments}
\label{sec:exp}

\paragraph{Main results and VQA scaling.}
The challenge~\citep{huang2026nureasoning} scores a 5\,s ego plan by NPS (75\%) and scene VQA (25\%; details:
Appendix~\ref{app:impl}). Our entry ranks 1\textsuperscript{st} overall, in planning, and in reasoning (Table~\ref{tab:leaderboard}). On test
planning (Table~\ref{tab:ablation}), sample averaging ($+0.017$) and diverse ensembling ($+0.021$) bring most of the gain, and agentic selection on the most divergent clips adds
$+0.006$. On reasoning (Table~\ref{tab:vqa-scaling}), data composition dominates: expanding weak question types gains
$+0.121$ over equal quotas, and further expansion with WOD-E2E initialization reaches 0.8373.

\begin{table}[t]
  \caption{Test reasoning across VQA recipes. Training QA counts are per pass.}
  \label{tab:vqa-scaling}
  \centering
  \small
  \setlength{\tabcolsep}{5pt}
  \begin{tabular}{lrll}
    \toprule
    Recipe & Training QA & Initialization & Test reasoning \\
    \midrule
    Equal type quotas & 167,660 & Alpamayo 1.5 & 0.7007 \\
    Expanded weak types & 872,057 & Alpamayo 1.5 & 0.8217 \\
    Further expanded weak types & 1,024,611 & WOD-E2E fine-tune & \textbf{0.8373} \\
    \bottomrule
  \end{tabular}\\[2pt]
\end{table}

\begin{figure}[t]
  \centering
  \includegraphics[width=\linewidth]{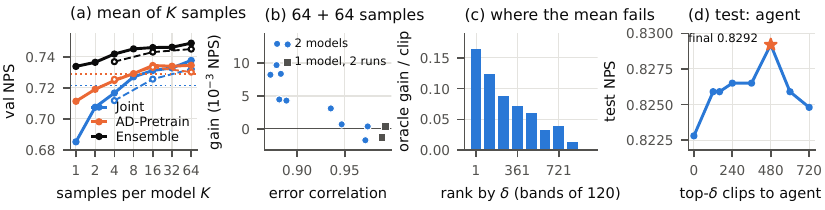}
  \caption{(a) Val NPS: mean (solid), medoid (dashed), greedy (dotted). (b) Gain of pooling two 64-sample sets over the
  better one vs.\ the error correlation of their mean plans. (c) Per-clip gain of picking the best candidate by ground
  truth (oracle), by $\delta$ rank in bands of 120. (d) Agent on test.}
  \label{fig:analysis}
\end{figure}

\paragraph{Sample averaging removes greedy bias.}
Averaging 64 samples beats greedy by $+0.016$ and one sample by $+0.052$
(Figure~\ref{fig:analysis}a), mainly through progress and human closeness (Table~\ref{tab:val-averaging}); the
medoid does no better. Averaging needs samples of one distribution: those of a 0.8B VLA gain $+0.006$ at a similar spread;
DrivoR's~\citep{kirby2026drivor} 64 proposals lose 0.113 (Table~\ref{tab:val-drivor}).

\paragraph{Diversity has to come from training.}
A second 64-sample run of one model changes NPS by less than 0.002, whereas 64 samples from each of two models beat
128 from one by $+0.005$. Gains track error decorrelation (Figure~\ref{fig:analysis}b): pairs from different lineages gain up to $+0.013$, pairs sharing initialization or data almost nothing.

\paragraph{Geometry finds where averaging fails.}
Direction splits (two of left, straight, and right $\ge$10\% each) occur on 3.6\% of validation clips, where the mean scores 0.698 vs.\ 0.841 for the best group. Ranking by $\delta$ finds them without labels: the top 480
clips hold 32 of the 36 splits and 75\% of the headroom of an oracle choice (Figure~\ref{fig:analysis}c).

\begin{figure}[t]
  \centering
  \includegraphics[width=\linewidth]{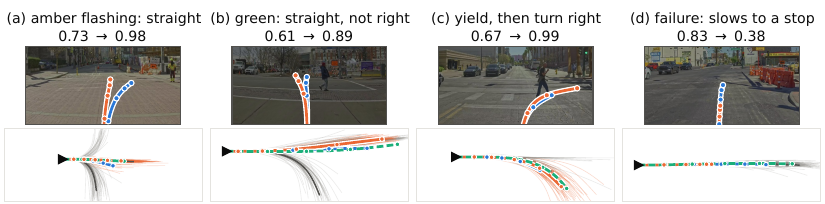}
  \caption{Agentic selection: mean (blue), agent's choice (orange), human (green), other candidates (dark grey), all 320
  samples (grey; chosen mode orange); dots at 1\,s; NPS of mean $\rightarrow$ choice.}
  \label{fig:qualitative}
\end{figure}

\paragraph{The agent should choose modes, not write plans.}
Writing its own plan, even with seven perception
tools, the coding agent trails the mean by 0.057 on the top 480, as its plans are slower and less human-like
(Table~\ref{tab:val-direct}). Choosing among VLA modes instead, it gains $+0.005$ on the top 120 (oracle $+0.023$),
keeps the mean on two-thirds of them, and helps twice as many clips as it hurts (Figure~\ref{fig:qualitative}). Test
NPS peaks at 480 clips (Figure~\ref{fig:analysis}d); beyond that, wrong switches outweigh the remaining headroom.

\section{Conclusion}

Extracting one executed plan from a multimodal distribution separates into two problems. Within a mode, averaging
across models diversified by training cancels errors. Across modes, geometry ($\delta$) finds where the mean fails
and a coding agent picks the mode, though its own plans fall short. This raises test planning to 0.8292; with
expanded weak VQA types (0.8373), we rank 1\textsuperscript{st} at 0.8312.

\bibliographystyle{plainnat}
\bibliography{refs}

\appendix

\section{Implementation details}
\label{app:impl}

The nuReasoning Challenge~\citep{huang2026nureasoning} scores long-tail driving by a 5\,s ego plan under NPS (75\%,
multiplying collision and drivable-area gates with progress, comfort, and human closeness as in
PDMS~\citep{dauner2024navsim}) and scene VQA (25\%); planning analyses use the 999 validation clips. Training uses
29,812 key frames (decision then trajectory) and 29,664 regular frames (trajectory only) at $544\times352$, with
displacements $[\Delta x_k,\Delta y_k]$ to two decimals. Members are full fine-tunes (lr $10^{-5}$, cosine decay, 3
epochs), except Object (LoRA on AD-Pretrain). RL starts from Joint (8 plans/scene, 8 scenes/step, lr $10^{-6}$, 500
steps, averaged over steps 300--450). The final entry merges two agent runs.

\paragraph{Direct-planning comparison.}
The agent that writes its own plan (Section~\ref{sec:exp}) receives the same test-available inputs (eight camera
streams over the past 10\,s, ego states, navigation command and route, calibration) and, besides the Python shell and
image viewer, seven learned perception tools (two monocular depth estimators, optical flow, road layout, SAM3
segmentation, traffic-light recognition, DetAny3D 3D detection). It submits 51 poses at 10\,Hz (GPT-6.1-sol, high effort, 45\,min
limit, one session per clip). It is run on all top-480 validation clips by $\delta$ and a uniform random 120 of the
remaining 519, and scored with the same NPS as the pool mean.

\paragraph{DrivoR comparison.}
DrivoR~\citep{kirby2026drivor} (DINOv2 ViT-S/14 with LoRA, 16 register tokens per camera, 64 trajectory queries, and a
scorer predicting NPS sub-scores whose arg-max is the plan) is fine-tuned from its NAVSIM checkpoint on challenge
training frames with four cameras at $t-1$ and $t$\,s and the ego status, regressing 10 poses up to 5\,s
(winner-takes-all L1, 10 epochs). The 0.8B VLA fine-tunes Qwen3.5-0.8B
with our plan format (decision, then five displacements) on eight cameras at $t$ and $t-1$\,s.
Table~\ref{tab:val-drivor} compares DrivoR's 64 proposals with 64 samples (temperature 1.0) of each VLA on the 999
validation clips.

\raggedbottom
\section{Validation details}
\label{app:val}

Tables~\ref{tab:val-averaging}--\ref{tab:val-agent-choices} give the validation numbers behind
Section~\ref{sec:exp}, one comparison per table. Collision and drivable area are the shares of clips that pass each
gate; top $N$ are the $N$ validation clips with the largest $\delta$. The mean in each table is taken over the samples
named in its caption, so its NPS differs between tables. For example, Joint's 64 samples score 0.738, and the
five-model ensemble scores 0.749.

\paragraph{Sample averaging.}
Table~\ref{tab:val-averaging} compares four ways to get one plan from Joint. The mean of 64 samples scores highest.
Greedy decoding passes the collision and drivable-area gates about as often as the mean, but it is more conservative:
progress is 0.893 against 0.943. A single sample makes more progress than greedy decoding but strays further from the
human trajectory. The mean beats both on progress and on human closeness. The medoid, the sample closest to all
others, falls between greedy decoding and the mean.

\noindent\begin{minipage}{\linewidth}
  \captionof{table}{Sample averaging (Joint, 999 validation clips); bold marks the best in each column. One sample is averaged
  over four random draws.}
  \label{tab:val-averaging}
  \centering
  \small
  \setlength{\tabcolsep}{6pt}
  \begin{tabular}{lcccccc}
    \toprule
    Plan & NPS & Collision & Drivable area & Progress & Comfort & Human closeness \\
    \midrule
    One sample & 0.685 & 0.899 & 0.939 & 0.922 & 0.996 & 0.660 \\
    Greedy decoding & 0.721 & \textbf{0.912} & \textbf{0.945} & 0.893 & 0.998 & 0.736 \\
    Medoid of 64 samples & 0.732 & 0.908 & 0.943 & 0.931 & \textbf{0.999} & 0.745 \\
    Mean of 64 samples & \textbf{0.738} & 0.910 & 0.944 & \textbf{0.943} & \textbf{0.999} & \textbf{0.747} \\
    \bottomrule
  \end{tabular}
\end{minipage}\par\bigskip

Table~\ref{tab:val-drivor} asks whether averaging works for any set of candidates. For both VLAs, the mean of 64
samples beats the model's own plan, by $+0.005$ for AD-Pretrain and $+0.006$ for the 0.8B VLA. For DrivoR, the mean of
its 64 proposals loses 0.113 to the proposal its scorer selects. Human closeness drops from 0.682 to 0.531, and the
share of collision-free clips from 0.883 to 0.804.

A wide spread alone does not explain this. The 0.8B VLA's samples spread more than twice as far as AD-Pretrain's
(3.55\,m vs.\ 1.51\,m), close to DrivoR's 4.78\,m. Their mean still helps. We attribute the difference to where
the candidates come from. VLA samples are draws from one distribution, and averaging them cancels their random errors.
DrivoR's proposals are not such draws: a winner-takes-all loss trains each to cover a different maneuver, so their
mean lies between maneuvers.

\noindent\begin{minipage}{\linewidth}
  \captionof{table}{Averaging 64 samples of one model vs.\ 64 learned proposals (999 validation clips); bold marks the
  better of own plan and mean. Spread: mean distance of the candidates' 5\,s points to their mean (median over clips).
  Own plan: greedy decoding for the VLAs, the selected proposal for DrivoR.}
  \label{tab:val-drivor}
  \centering
  \small
  \setlength{\tabcolsep}{3pt}
  \begin{tabular}{llcccccc}
    \toprule
    Candidates & Plan & Spread & NPS & Collision & Drivable area & Progress & Human closeness \\
    \midrule
    AD-Pretrain, 64 samples & own plan & 1.51\,m & 0.729 & \textbf{0.918} & \textbf{0.946} & 0.908 & 0.733 \\
     & mean & & \textbf{0.734} & 0.911 & 0.944 & \textbf{0.939} & \textbf{0.738} \\
    \midrule
    0.8B VLA, 64 samples & own plan & 3.55\,m & 0.659 & \textbf{0.874} & 0.940 & 0.901 & 0.653 \\
     & mean & & \textbf{0.665} & 0.854 & 0.940 & \textbf{0.949} & \textbf{0.654} \\
    \midrule
    DrivoR, 64 proposals & own plan & 4.78\,m & \textbf{0.690} & \textbf{0.883} & \textbf{0.945} & 0.931 & \textbf{0.682} \\
     & mean & & 0.577 & 0.804 & 0.928 & \textbf{0.963} & 0.531 \\
    \bottomrule
  \end{tabular}
\end{minipage}\par\bigskip

\paragraph{Model diversity.}
Table~\ref{tab:val-samples} keeps 128 samples and changes where they come from. A second 64-sample run of the same
model changes NPS by at most 0.0013. Taking 64 samples from each of two different models instead gains $+0.0050$,
averaged over all 10 pairs of members. Past 64 samples, extra samples from one model add nothing, while a second model
still helps.

\noindent\begin{minipage}{\linewidth}
  \captionof{table}{More samples from one model vs.\ samples from two models, at 128 samples (validation NPS). Two runs are
  two independent 64-sample runs of the same model; change is against the row above.}
  \label{tab:val-samples}
  \centering
  \small
  \setlength{\tabcolsep}{6pt}
  \begin{tabular}{lccc}
    \toprule
    Pool & Samples & NPS & Change \\
    \midrule
    Joint, one run & 64 & 0.7376 & \\
    Joint, two runs & 128 & 0.7363 & $-0.0013$ \\
    \midrule
    Object, one run & 64 & 0.7360 & \\
    Object, two runs & 128 & 0.7364 & $+0.0004$ \\
    \midrule
    One model, two runs (average of the two above) & 128 & 0.7363 & \\
    Two different models (average of all 10 pairs) & 64 + 64 & \textbf{0.7413} & $+0.0050$ \\
    \bottomrule
  \end{tabular}
\end{minipage}\par\bigskip

Table~\ref{tab:val-pairs} groups the pairs by what the two members share. In the first group, neither member starts
from the other, and their training recipes differ. The errors of their mean plans correlate at 0.87 to 0.89, and
pooling gains $+0.004$ to $+0.013$. In the second group, one member starts from the other, or both follow the same
training recipe. Their errors correlate at 0.94 to 0.97, and pooling gains at most $+0.003$. Two runs of one model
correlate at 0.99 and gain nothing. Useful diversity therefore comes from training, not from sampling.

\noindent\begin{minipage}{\linewidth}
  \captionof{table}{Pooling two members (64 + 64 samples, validation NPS): gain over the better member against the
  correlation of their mean-plan errors (Figure~\ref{fig:analysis}b). For two runs of one model, the gain is over
  the first run.}
  \label{tab:val-pairs}
  \centering
  \small
  \setlength{\tabcolsep}{6pt}
  \begin{tabular}{llccc}
    \toprule
    Pair & Shared & Error correlation & Pair NPS & Gain \\
    \midrule
    AD-Pretrain + RL & -- & 0.87 & 0.7427 & $+0.0082$ \\
    Joint + Object & -- & 0.88 & 0.7473 & $+0.0097$ \\
    RL + Object & -- & 0.88 & \textbf{0.7489} & \textbf{+0.0129} \\
    Joint + AD-Pretrain & -- & 0.88 & 0.7421 & $+0.0045$ \\
    Object + WOD-init & -- & 0.88 & 0.7444 & $+0.0084$ \\
    AD-Pretrain + WOD-init & -- & 0.89 & 0.7392 & $+0.0043$ \\
    \midrule
    RL + WOD-init & training recipe (via Joint) & 0.94 & 0.7380 & $+0.0031$ \\
    Joint + WOD-init & training recipe & 0.95 & 0.7383 & $+0.0007$ \\
    Joint + RL & initialization & 0.97 & 0.7359 & $-0.0017$ \\
    AD-Pretrain + Object & initialization & 0.97 & 0.7364 & $+0.0004$ \\
    \midrule
    Joint, two runs & same model & 0.99 & 0.7363 & $-0.0013$ \\
    Object, two runs & same model & 0.99 & 0.7364 & $+0.0004$ \\
    \bottomrule
  \end{tabular}
\end{minipage}\par\bigskip

\paragraph{The agent.}
Table~\ref{tab:val-direct} tests whether the agent can replace the VLAs as the planner. Its own plans score below the
ensemble mean in every group of clips, by 0.057 on the top 480. They pass the safety gates about as often as the mean.
On the top 120 they pass more often: the share of collision-free clips rises from 0.863 to 0.904. The loss comes from
progress and human closeness: the agent drives more slowly and further from the human trajectory. On the top 480, its
plan is worse than the mean on 271 clips and better on 170. We therefore use the agent to choose among VLA plans, not
to write its own.

\noindent\begin{minipage}{\linewidth}
  \captionof{table}{The coding agent writing its own plan vs.\ the ensemble mean on validation (setup in
  Appendix~\ref{app:impl}); bold marks the better of the two. The top 120 are part of the top 480; rest 120: a
  uniform random 120 of the other 519 clips. Better / worse: clips where the agent's plan scores above / below the
  mean. Comfort is 1.000 in every row.}
  \label{tab:val-direct}
  \centering
  \small
  \setlength{\tabcolsep}{4pt}
  \begin{tabular}{llcccccc}
    \toprule
    Clips & Plan & NPS & Collision & Drivable area & Progress & Human closeness & Better / worse \\
    \midrule
    Top 480 & mean & \textbf{0.685} & 0.900 & 0.950 & \textbf{0.940} & \textbf{0.628} & \\
     & agent's plan & 0.628 & 0.900 & \textbf{0.958} & 0.890 & 0.524 & 170 / 271 \\
    \midrule
    Top 120 & mean & \textbf{0.599} & 0.863 & 0.967 & \textbf{0.920} & \textbf{0.477} & \\
     & agent's plan & 0.574 & \textbf{0.904} & \textbf{0.992} & 0.831 & 0.396 & 51 / 64 \\
    \midrule
    Rest 120 & mean & \textbf{0.768} & 0.892 & \textbf{0.942} & \textbf{0.951} & \textbf{0.849} & \\
     & agent's plan & 0.742 & \textbf{0.912} & 0.933 & 0.919 & 0.787 & 39 / 65 \\
    \bottomrule
  \end{tabular}
\end{minipage}\par\bigskip

Table~\ref{tab:val-modes} compares the agent's choices with their ceiling, the best candidate picked by ground truth.
Every gain is averaged over all 999 clips, with unchanged clips counted as zero, so it adds directly to the validation
NPS of the mean. Picking the best candidate on every clip would add $+0.071$. On the top 120 alone, it would add
$+0.023$. These clips are an eighth of the set but hold a third of the oracle's gain. The agent gains $+0.005$ on
them, about a fifth of this ceiling.

\noindent\begin{minipage}{\linewidth}
  \captionof{table}{Mode selection on validation: NPS gain over the ensemble mean, measured over all 999 clips. On
  all clips, the oracle lifts NPS from 0.749 to 0.820.}
  \label{tab:val-modes}
  \centering
  \small
  \setlength{\tabcolsep}{6pt}
  \begin{tabular}{llc}
    \toprule
    Clips & Choice & NPS gain \\
    \midrule
    All 999 & best candidate (oracle) & $+0.0711$ \\
    Top 120 & best candidate (oracle) & $+0.0228$ \\
    Top 120 & agent & $+0.0049$ \\
    \bottomrule
  \end{tabular}
\end{minipage}\par\bigskip

Table~\ref{tab:val-agent-choices} breaks the agent's 120 choices down. It keeps the ensemble mean on 80 clips. It
switches to a cluster mean on 34 clips, helping 19 and hurting 12. It switches to a left, straight, or right group on
6 clips, helping 5 and hurting none. The 6 direction switches add about as much NPS as the 34 cluster switches, so
each direction switch gains far more. In total, the agent helps 24 clips and hurts 12.

\noindent\begin{minipage}{\linewidth}
  \captionof{table}{The agent's choices on the top 120 validation clips, against the ensemble mean (NPS gain over all 999
  clips).}
  \label{tab:val-agent-choices}
  \centering
  \small
  \setlength{\tabcolsep}{6pt}
  \begin{tabular}{lcccc}
    \toprule
    Agent's choice & Clips & Better & Worse & NPS gain \\
    \midrule
    Keeps the ensemble mean & 80 & -- & -- & -- \\
    A cluster mean & 34 & 19 & 12 & $+0.0026$ \\
    A left, straight, or right group mean & 6 & 5 & 0 & $+0.0023$ \\
    \midrule
    All & 120 & 24 & 12 & $+0.0049$ \\
    \bottomrule
  \end{tabular}
\end{minipage}\par\bigskip

\end{document}